%% file: main.tex
\documentclass[10pt,twocolumn,letterpaper]{article}

\usepackage[pagenumbers]{cvpr}
\usepackage{float}
\usepackage{newfloat}
\usepackage{listings}
\usepackage{makecell}
\usepackage{amsmath}
\usepackage{graphicx}
\usepackage{subcaption}
\usepackage{adjustbox}
\usepackage{bibentry}
\usepackage{pifont}
\usepackage{multirow}

\input{preamble}
\DeclareCaptionStyle{ruled}{labelfont=normalfont,labelsep=colon,strut=off}

\lstdefinestyle{prompt}{
    frame=single,
    backgroundcolor=\color{gray!10},
    basicstyle=\ttfamily\small,
    keywordstyle=\color{blue},
    commentstyle=\color{gray},
    stringstyle=\color{red},
    showstringspaces=false,
    breaklines=true,
    captionpos=b,
    numbers=left,
    numberstyle=\tiny\color{gray}
}

\AtBeginDocument{
  
  \crefname{listing}{Prompt}{Prompts}
  \Crefname{listing}{Prompt}{Prompts}
}

\definecolor{cvprblue}{rgb}{0.21,0.49,0.74}
\usepackage[pagebackref,breaklinks,colorlinks,allcolors=cvprblue]{hyperref}

\def\confName{CVPR}
\def\confYear{2027}

\title{Learning from Instructors: Instruction-Guided Tai Chi Action Quality Assessment without Task-Specific Annotations and Training}

\author{
  Qingwei Shen, Yuchuan Deng, Hongyang Li, Zijie Xin, Jingyu Liu,\\
  Ruihong Yin\thanks{Corresponding author.}, Juan Zhong, Fugui Gao, and Xirong Li\\
  Renmin University of China
}

\begin{document}
\raggedbottom
\maketitle

\input{sec/0_abstract}
\input{sec/1_intro}
\input{sec/2_relatedwork}
\input{sec/3_method}
\input{sec/4_exps}
\input{sec/5_conclusion}

\clearpage
{
    \small
    \bibliographystyle{ieeenat_fullname}
    \bibliography{main}
}

\end{document}

%% file: sec/0_abstract.tex
\begin{abstract}
Action Quality Assessment (AQA) for Tai Chi is challenging because technical instructions prescribe specific movements at specific moments. This requirement makes annotations difficult to obtain and limits the use of annotation-dependent methods. AQA with pre-trained multimodal large language models (MLLMs) can ease this problem, but it is limited by inaccurate visual perception. To address these challenges, we propose a novel framework named TaiChiCoach, using technical instructions and instructor demonstrations to generate coaching feedback without task-specific annotations or additional model training. The framework proceeds in four steps. First, Human Pose Estimation reconstructs 3D human poses from the videos. Second, Instruction-Guided Checkpoint Design translates technical instructions into checkpoints computable from the poses. Third, Checkpoint-Based Moment Localization uses these checkpoints to locate assessment moments. Fourth, Evidence-Grounded Feedback Generation prompts an MLLM to compare practitioner and instructor checkpoint values, diagnose execution errors and generate coaching feedback, reducing reliance on direct visual perception. To the best of our knowledge, this is the first work to provide coaching feedback for Tai Chi. Human evaluation shows that the generated coaching feedback is judged reasonable in 88.5\% cases.
\end{abstract}

%% file: sec/1_intro.tex
\section{Introduction}
\label{sec:intro}

Tai Chi is a popular daily fitness exercise. Instructors can help practitioners identify and correct execution errors. However, such guidance is not always available. Therefore, automated action quality assessment based on Tai Chi videos can bridge this gap.

Tai Chi forms follow technical instructions that specify the posture and coordination of body parts. Some movement details relevant to these instructions, such as joint angles and relative joint positions, are more clearly observable at particular moments during execution. Therefore, providing useful coaching feedback requires determining when to inspect a movement, which joint relationships to examine, and how to use the resulting evidence to identify execution errors and provide corrective guidance.

Existing Tai Chi AQA studies~\cite{tits2018umons, hou2025interpretable, wang2026taichi} primarily characterize overall form-level scores, paying less explicit attention to which movement phases are more relevant to assessing specific technical requirements. More broadly, AQA research~\cite{xu2022finediving, zhang2023logo, bai2022action} has explored fine-grained temporal annotations and modeling to capture the internal structure of action sequences, improving the assessment performance. However, these approaches remain focused on score prediction, offering limited guidance on specific execution errors and how to correct them.

\begin{figure*}[t]
  \centering
   \includegraphics[width=1.0\linewidth]{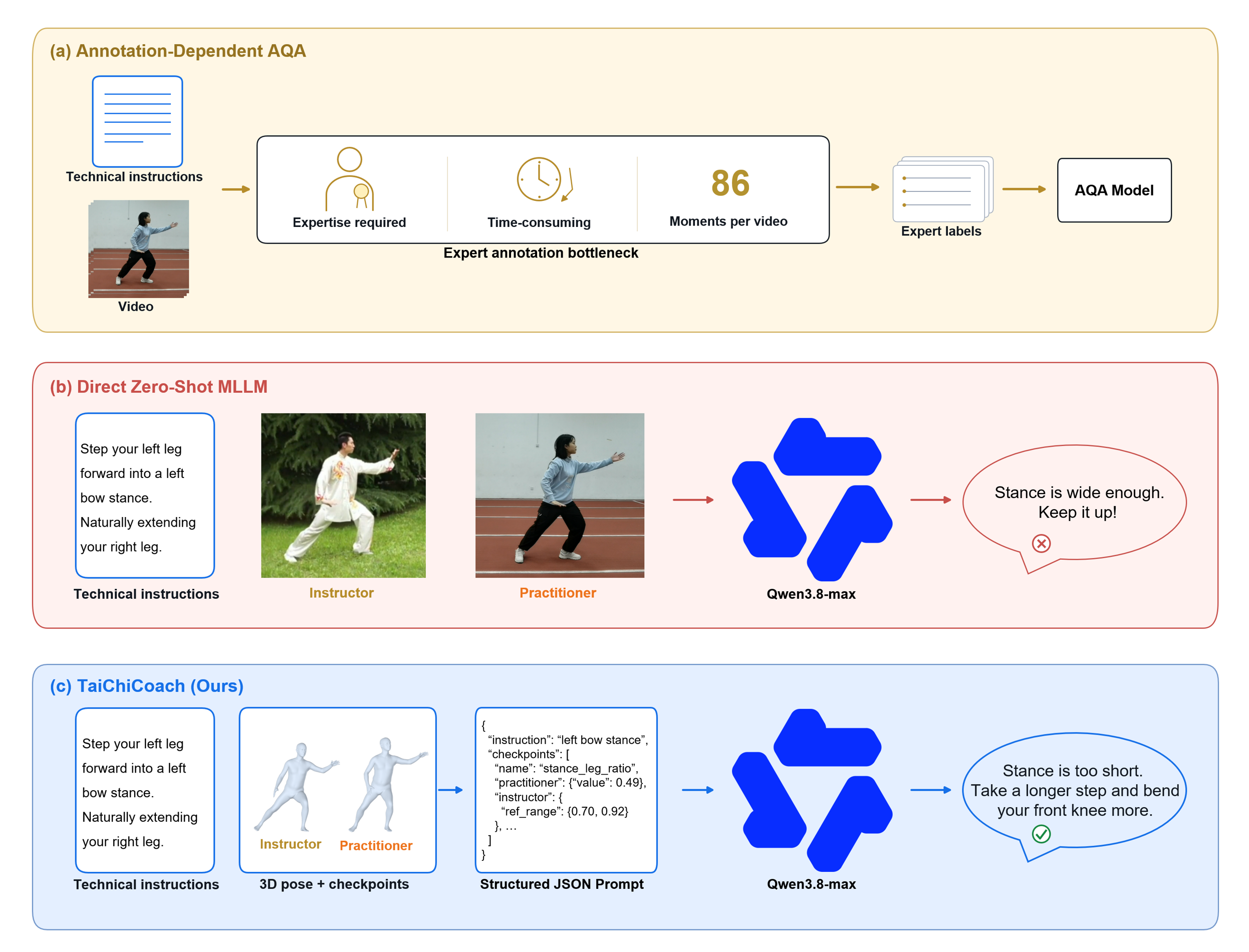}

   \caption{\textbf{TaiChiCoach \emph{vs.} its predecessors.} (a) Annotation-Dependent AQA: Collecting fine-grained coaching annotations for Tai Chi requires domain expertise and involves examining multiple assessment moments within long movement sequences, making the process time-consuming. (b) Direct Zero-Shot MLLM: Direct Zero-Shot MLLM (\eg, Qwen-3.8-Max~\cite{qwen38}) for Tai Chi AQA struggles to accurately understand human pose from the videos and identify execution errors. (c) TaiChiCoach (Ours): Our TaiChiCoach can diagnose the execution errors accurately and generate actionable coaching feedback, without task-specific annotation and additional model training.}
   \label{fig:teaser}
\end{figure*}

Recent approaches~\cite{ashutosh2025expertaf, Ji_2026_CVPR, zhang2024narrative, dong2026bot}, such as TechCoach~\cite{li2026techcoach} and AgentCoach~\cite{ma2026agentcoach}, move beyond numerical scoring to generate coaching feedback. However, such methods require task-specific training on data annotated with coaching feedback. Collecting fine-grained coaching annotations for the 24-form Tai Chi routine is particularly costly because of its diverse forms, long motion sequences, and dependence on domain expertise. Pretrained MLLMs~\cite{comanici2025gemini, wang2025internvl3, qwen38}, with their capacity for zero-shot generalization, offer a potential alternative without task-specific fine-tuning. Nevertheless, applying them directly to Tai Chi AQA does not guarantee accurate understanding of human poses. Our experiments show that, in a zero-shot setting, MLLM can misjudge fine-grained pose details, resulting in incorrect coaching feedback for Tai Chi AQA. For example, the model misunderstand the practitioner’s stance sufficiently wide and provides positive feedback instead of identifying the execution error (see ~\cref{fig:teaser}b). These observations motivate comparing practitioner and instructor movements using 3D pose to provide explicit evidence for coaching feedback. 

Motivated by these challenges, this work proposes a novel instruction-guided framework for Tai Chi action quality assessment that generates coaching feedback without task-specific annotation and additional model training. Using the instructor’s demonstrations as a reference, this framework comprises four key steps. First, \emph{Human Pose Estimation} reconstructs 3D poses from both instructor and practitioner videos. This reduces reliance on direct visual understanding. Second, \emph{Instruction-Guided Checkpoint Design} maps technical instructions to checkpoints defined by computable pose measurements, making the corresponding assessment requirements explicit and measurable. Third, \emph{Checkpoint-based Moment Localization} derives the assessment moments from these checkpoints, aligning temporal frame selection with the technical instructions. Fourth, \emph{Evidence-Grounded Feedback Generation} compares practitioner and instructor checkpoint measurements, identifies execution errors, and generates coaching feedback. This links potential execution errors and corrective suggestions to observable instruction-guided pose evidence.

To the best of our knowledge, this is the first work to generate coaching feedback for Tai Chi action quality assessment. Our contributions are summarized as follows:
\begin{itemize}
    \item We propose a novel instruction-guided framework for Tai Chi AQA, without task-specific annotation and additional model training.
    \item We introduce Instruction-Guided Checkpoint Design to translate technical instructions into measurable pose checkpoints.
    \item We develop Checkpoint-based Moment Localization to locate suitable assessment moments based on the computable checkpoints.
    \item We devise Evidence-Grounded Feedback Generation to recognize execution errors and generate coaching feedback using pose evidence from specific moments and checkpoints. 
    \item Human evaluation shows an agreement rate of 88.5\%, supporting the effectiveness of our framework.
\end{itemize}

%% file: sec/2_relatedwork.tex
\section{Related Work}
\label{sec:related}

\subsection{AQA for Tai Chi} 
Existing research on Tai Chi AQA~\cite{tits2018umons, hou2025interpretable, wang2026taichi} has developed dedicated datasets and assessment methods. In detail, UMONS-TAICHI~\cite{tits2018umons} introduces a multimodal Tai Chi motion capture dataset in which each video is labeled with a ranking scale between 0 and 10. ~\cite{hou2025interpretable} proposes a two-stage framework that first estimates 3D human poses and then applies improved Dynamic Time Warping (DTW)~\cite{sakoe1978dynamic} to compare static and dynamic features between the practitioner' pose and the standard pose. TaiChi-AQA~\cite{wang2026taichi} provides multi-dimensional form-level scores, along with an attention-based framework for score prediction. However, overall skill ratings and form-level scores alone do not specify when a particular technical requirement should be checked or which joint relationships provide the assessment evidence. Furthermore, these methods do not offer actionable coaching feedback to guide daily Tai Chi practice.

\subsection{Fine-Grained Temporal Modeling for AQA} 

AQA studies~\cite{xu2022finediving, zhang2023logo, bai2022action, ge2026mn, xu2024fineparser, xu2024vision, an2024multi, dong2026uil, gedamu2024self} have explored fine-grained temporal modeling to capture the internal structure of action sequences. For example, FineDiving~\cite{xu2022finediving} introduces a diving dataset in which each action is manually decomposed into consecutive steps with sub-action labels and temporal boundaries. It also proposes a procedure-aware assessment method that segments input videos into steps and uses cross-attention~\cite{vaswani2017attention} to compare their step-level features for score prediction. LOGO~\cite{zhang2023logo} extends the fine-grained temporal annotation to multi-person long-form artistic swimming, providing frame-wise action and formation annotations. TPT~\cite{bai2022action} adopts a set of learnable queries to implicitly capture fine-grained temporal structure of an action. These studies demonstrate the benefits of fine-grained temporal modeling for AQA. However, they primarily focus on score prediction, offering limited support for identifying specific execution errors and providing suggestions on how to correct them.

\subsection{Coaching Feedback Generation for AQA} 
Another line of work~\cite{zhang2024narrative, ashutosh2025expertaf, Ji_2026_CVPR, zheng2026fitaqa, ashutosh2026learning, bianchi2026profvlm, dong2026bot, noworolnik2025assessing} focuses on generating coaching feedback. For instance, NAE~\cite{zhang2024narrative} introduces narrative action evaluation to generate professional feedback on diving execution. ExpertAF~\cite{ashutosh2025expertaf} combines video and 3D pose to produce actionable expert commentary and corrective demonstrations for physical activity. BioCoach~\cite{Ji_2026_CVPR} presents a biomechanics-grounded vision-language framework to yield fitness coaching feedback. These approaches move beyond numerical scoring, but rely on task-specific training with expert-annotated feedback, making data preparation and model adaptation costly.

To reduce dependence on task-specific annotations and training, recent work has investigated the potential of pretrained MLLMs~\cite{li2024llava, comanici2025gemini, wang2025internvl3, qwen38, wu2024deepseekvl2mixtureofexpertsvisionlanguagemodels, touvron2023llama} for AQA. ~\cite{velesaca2026can} measures the zero-shot scoring capability of pretrained MLLMs for AQA, which demonstrates only modest performance. ~\cite{henriques2026can} observes that off-the-shelf MLLMs over-rely on prior knowledge when assessing action quality. These findings motivate exploring prior knowledge to support assessment. AgentCoach~\cite{ma2026agentcoach} explores this direction by combining MLLM reasoning with 3D pose~\cite{lugaresi2019mediapipe} to generate coaching feedback. By linking coaching points to specific pose-related parameters, it provides an initial exploration of when and where to check the action. However, these correspondences rely on a manually constructed taxonomy. 

Inspired by these studies, we propose an instruction-guided framework for Tai Chi AQA that uses technical instructions to determine when to examine a technical requirement and which joint relationships to measure. 3D pose provides explicit and computable movement evidence for comparison between instructor and practitioner, reducing reliance on direct video understanding by MLLMs. Pretrained MLLMs interpret this evidence according to the technical instructions to identify execution errors and generate coaching feedback, without task-specific annotations and additional model training.

%% file: sec/3_method.tex
\section{Method}
\label{sec:method}

\begin{figure*}[t]
  \centering
   \includegraphics[width=1.0\linewidth]{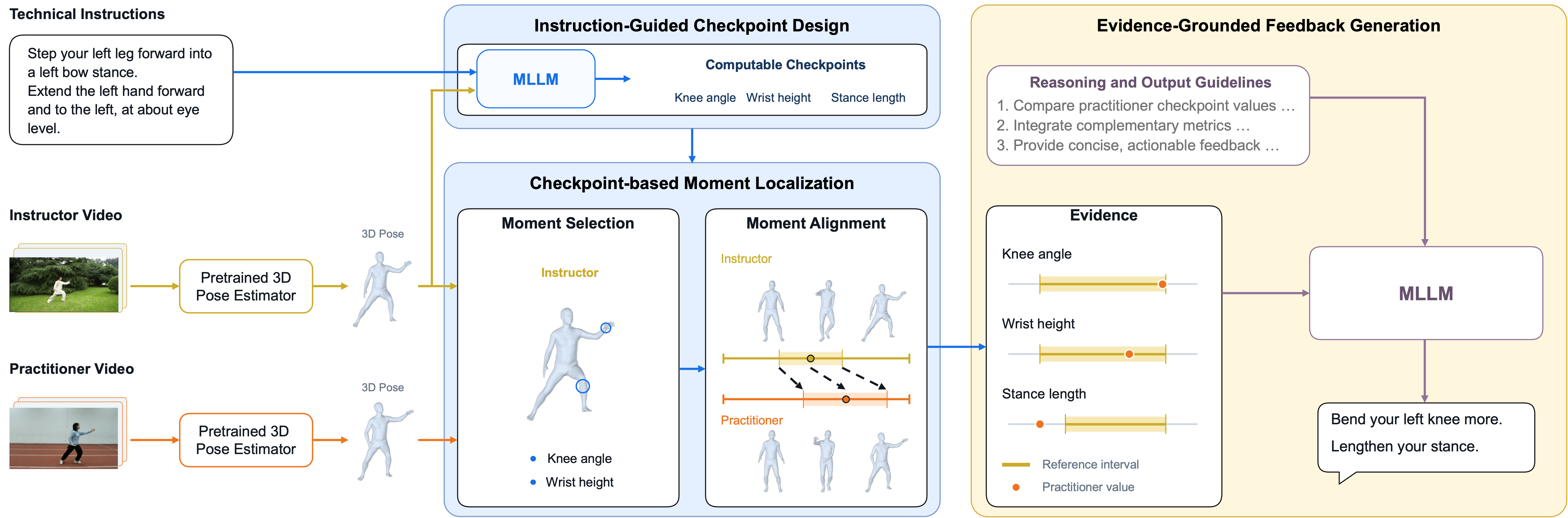}

   \caption{\textbf{Framework of our proposed TaiChiCoach.} A pretrained 3D pose estimator first reconstructs 3D human poses from instructor and practitioner videos. Then, Instruction-Guided Checkpoint Design extracts computable checkpoints from Tai Chi technical instructions. Checkpoint-based Moment Localization uses these checkpoints to locate assessment moments in an instructor demonstration and transfers them to other videos through DTW alignment. Finally, Evidence-Grounded Feedback Generation guides an MLLM to identify execution errors and generate actionable coaching feedback, using structured checkpoint measurements at the selected moments as evidence.}
   \label{fig:framework}
\end{figure*}

This work aims to use Tai Chi instructions as guidance and the instructor's video as a reference to generate coaching feedback for Tai Chi, without task-specific annotation and additional model training. As illustrated in ~\cref{fig:framework}, the framework takes Tai Chi technical instructions and videos of the instructor and practitioner as inputs and comprises four steps: (1) \emph{Human Pose Estimation}, which reconstructs 3D pose to support the visual understanding of MLLM; (2) \emph{Instruction-Guided Checkpoint Design}, which constructs computable checkpoints from Tai Chi technical instructions; (3) \emph{Checkpoint-based Moment Localization}, which locates assessment moments based on these checkpoints; and (4) \emph{Evidence-Grounded Feedback Generation}, which utilizes an MLLM to compare instructor and practitioner checkpoint measurements at the localized moments, identify execution errors, and generate coaching feedback.

\subsection{Human Pose Estimation}
\label{sec: 3dpose}

To address MLLMs’ limitations in understanding human poses from video, this work first extracts 3D human poses from both instructor and practitioner videos. The pretrained Fast SAM 3D Body~\cite{yang2026fast} is used, which includes an MHR-to-SMPL conversion module. This whole process to obtain the SMPL representation is denoted by
\begin{equation}
    (J_t, \theta_t) = \mathcal{F}(I_t)
\end{equation}
where $I_t \in \mathbb{R}^{H \times W \times 3}$ is one frame in the video, and $J_t \in \mathbb{R}^{24 \times 3}$ denotes predicted 3D joint coordinates. $\theta_t$ contains the estimated SMPL rotation and shape parameters.

Then, the SMPL pose parameters are applied in the following stages. In Checkpoint-based Moment Localization (see~\cref{sec: point2moment}), the joint coordinates support checkpoint measurement, while the joint rotations enable DTW-based alignment. Besides, we serialize joint names and 3D coordinates into structured prompts to provide pose evidence for Evidence-Grounded Feedback Generation (see~\cref{sec: feedback}).

\begin{figure*}[t]
  \centering
   \includegraphics[width=\linewidth,trim=7bp 0 7bp 0,clip]{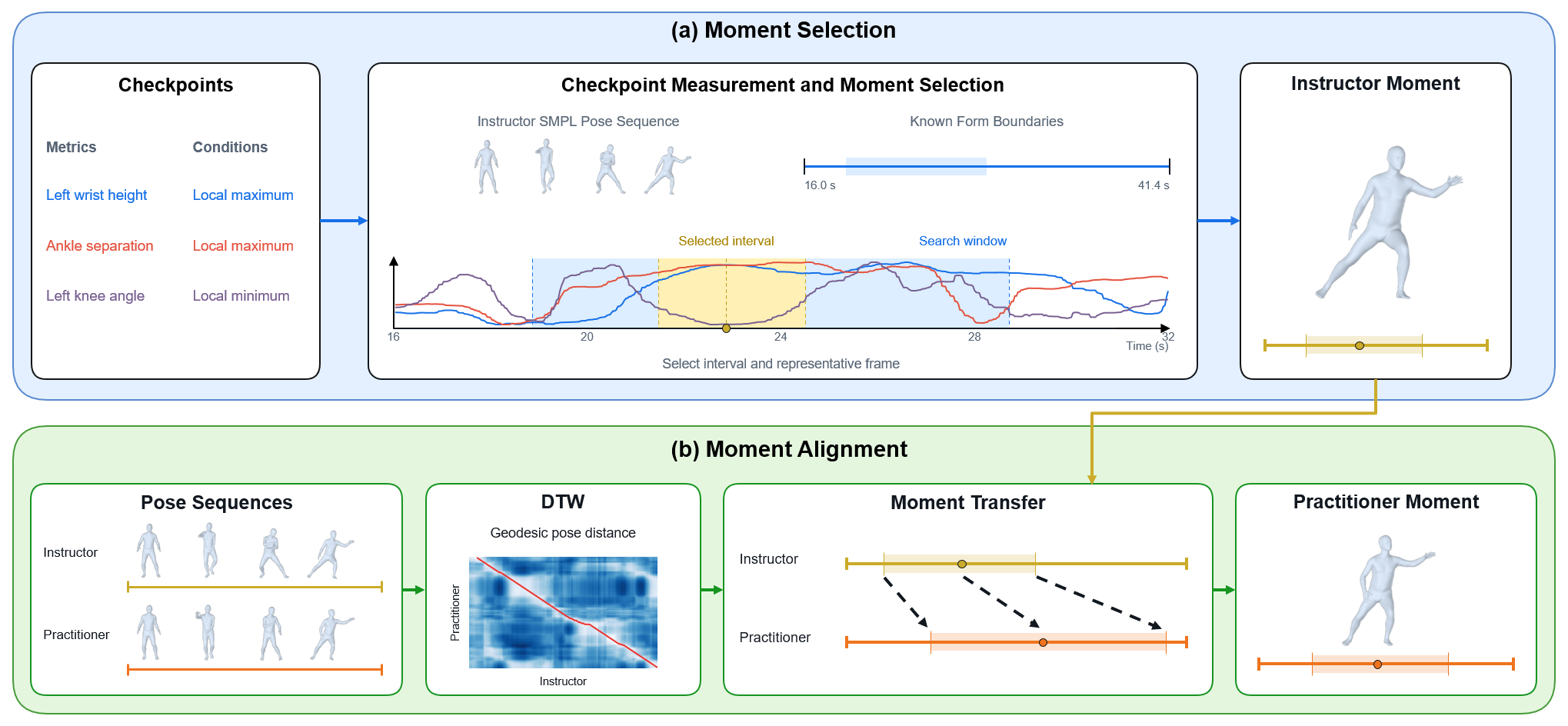}

   \caption{\textbf{Details of Checkpoint-based Moment Localization.} It includes two parts: (a) Moment Selection: The checkpoints measurements are first organized into time series. Then, a candidate interval and a representative frame within it are selected according to the checkpoint conditions. (b) Moment Alignment: DTW aligns pose sequences using the mean geodesic distance over SMPL parameters, transferring the selected instructor moments to target videos.}
   \label{fig:momentlocaization}
\end{figure*}

\subsection{Instruction-Guided Checkpoint Design}
\label{sec: instruct2point}

Instruction-Guided Checkpoint Design translates Tai Chi technical instructions into candidate checkpoints, each represented by computable pose metrics (\eg, left wrist height) and checking conditions (\eg, local maximum). The metrics specify which joint relationships to examine, while the conditions guide subsequent moment localization (see ~\cref{sec: point2moment}). The module comprises two steps:

\emph{Measurement Tool Definition.} We define a generic measurement based on SMPL joint coordinates. The available input points include SMPL joints and the midpoints between paired left and right joints at the hips, shoulders, wrists, and ankles. These points support four measurement operations: (1) three-point joint angles, such as the right shoulder-elbow-wrist angle; (2) four-point vector angles, such as the angle between the shoulder and hip lines; (3) directional joint offsets, such as the right wrist’s upward offset from the pelvis; and (4) Euclidean joint distances, such as the distance between the right wrist and pelvis. Each operation also specifies its input points and their order, calculation rule, measurement unit, and output components. 

\emph{Checkpoint Design.} We split the technical instructions into text segments at punctuation marks and assign each segment a unique identifier. The segments, complete technical instructions, form information, measurement specification, and output guidelines are then structured and prompted into a pretrained MLLM. The MLLM selects relevant joints or midpoints and combines them with the available operations to define pose measurements, and generate the corresponding temporal conditions for moment localization. For example, the requirement to keep the right elbow slightly bent can be associated with the angle formed by the right shoulder, elbow, and wrist, with the elbow as the vertex.

For each text segment, the MLLM produces a checkpoint and classifies it as direct, proxy, or unsupported based on the evidence from joint measurements. Observation limitations are explicitly recorded for requirements involving palm orientation, muscle relaxation, or actual weight bearing. The same measurement may support multiple checkpoints.

\subsection{Checkpoint-based Moment Localization}
\label{sec: point2moment}
Based on the checkpoints measurements and conditions obtained in ~\cref{sec: instruct2point}, Checkpoint-based Moment Localization identifies assessment moments (\ie, when to assess) in an instructor demonstration and transfers them to practitioner or other instructor videos through DTW alignment. As presented in ~\cref{fig:momentlocaization}, it comprises two steps:

\emph{Moment Selection.} 
We first compute the checkpoint measurements defined in ~\cref{sec: instruct2point} for each frame of the instructor demonstration and organize them into scalar time series. These series are smoothed using a sliding-window median filter, and temporal derivatives are estimated to capture changes and stability. For each target assessment moment, we evaluate temporal conditions within a predefined part of the corresponding form. Each condition converts the relevant measurement values or derivatives into frame-level scores between 0 and 1. We combine these condition scores through a weighted average to obtain a frame-level localization score. Candidate intervals are identified using the score thresholds and minimum-duration requirements of the essential conditions. An interval and its representative moment are then selected according to the corresponding predefined selection policy.

\emph{Moment Alignment.} 
To address differences in execution speed, we use DTW~\cite{sakoe1978dynamic} to establish frame correspondences between Tai Chi videos. The alignment cost between two frames is defined as the mean geodesic distance over the SMPL joint rotations. Based on these frame-level costs, DTW finds an alignment path that preserves temporal order and minimizes the cumulative frame-level cost.

\subsection{Evidence-Grounded Feedback Generation}
\label{sec: feedback}

Evidence-Grounded Feedback Generation identifies potential execution errors and generates coaching feedback from pose evidence. It comprises two stages:

\emph{Evidence Preparation.}
We compute the selected checkpoint measurements for the practitioner and instructors. To account for variation across instructor demonstrations, we construct two reference intervals for each checkpoint from valid instructor summaries: (1) $[m - 2MAD, m + 2MAD]$, where $m$ and $MAD$ denote the median and median absolute deviation across instructors. (2) $[P10, P90]$, where $P10$ and $P90$ are the 10th and 90th percentiles of these measurements. The practitioner’s value is classified as below, within, or above each interval. Disagreement between these two comparisons is recorded as a reliability warning, alongside indicators of measurement stability. Then, we combine the resulting evidence with technical instructions and checkpoint measurement definitions to form a structured textual input for \mbox{MLLM reasoning.}
\looseness=1

\emph{Reasoning.}
Guided by explicit reasoning and output instructions, the MLLM first interprets checkpoint comparisons according to the technical instructions, treating reference intervals as descriptive evidence. Then, it combines relevant comparisons to generate up to three prioritized findings with coaching suggestions, each linked to instruction segments and numerical evidence. Unusable measurements cannot support findings, while reliability warnings require tentative conclusions. The model may return no findings when evidence is insufficient.

%% file: sec/4_exps.tex
\section{Experiments}
\label{sec:exps}

\subsection{Dataset and Evaluation Metrics}

\textbf{Dataset.}
We collected 56 practitioner videos and 146 instructor videos of Tai Chi, then selected ten videos from each group with the best filming conditions and segmented them into 24 form-level clips, yielding 480 clips in total. Measurements from the ten selected instructors provide the reference checkpoint values for assessment.

Given the effort required for precise temporal annotation, we label ground-truth timestamps for seven intermediate moments from the first three forms of a single instructor video to evaluate moment localization. For coaching feedback generation, we consider 52 assessment moments per practitioner, including 24 final postures and 28 intermediate moments, yielding 520 cases across ten practitioners.

\textbf{Evaluation Metrics.}
For moment localization, we report mean absolute error (MAE), normalized MAE (nMAE), and maximum absolute error (MaxAE). For $N$ evaluated moments, let $m_i = |\hat{t}_i-t_i|$ denote the absolute difference between the predicted and annotated timestamps, and let $T_i$ denote the duration of the corresponding Tai Chi form:
\begin{equation}
    \begin{aligned}
        \mathrm{MAE} &= \frac{1}{N}\sum_{i=1}^{N} m_i, \\
        \mathrm{nMAE} &= \frac{1}{N}\sum_{i=1}^{N}\frac{m_i}{T_i}, \\
        \mathrm{MaxAE} &= \max_{1 \leq i \leq N} m_i.
    \end{aligned}
\end{equation}
MAE and nMAE measure the average absolute timestamp error between predictions and annotations, MaxAE measures the largest absolute error. We report MAE and MaxAE in seconds and nMAE as a percentage. If moment $i$ has no valid prediction, its error is set to $T_i$.

For coaching feedback, we report the percentages of feedback units labeled as \emph{reasonable}, \emph{problematic}, and \emph{cannot judge} by human reviewers. We compute these percentages separately for diagnostic findings, corrective guidance sentences, and complete coach summaries, using the number of assessed units for each component as denominator.

\subsection{Implementation Details}
We use GPT-6 Astra~\cite{openai2026gpt6astra} offline to define computable checkpoints and moment localization conditions from the technical instructions. These specifications remain fixed during inference. All MLLM-based feedback generation settings use Qwen-3.8-Max~\cite{qwen38}, with temperature 0.2 and top-$p$ 0.8. Reasoning is enabled with a budget of 4,000 tokens, and the maximum output length is 16,384 tokens.

\begin{figure}[t]
  \centering
  \includegraphics[width=\columnwidth]{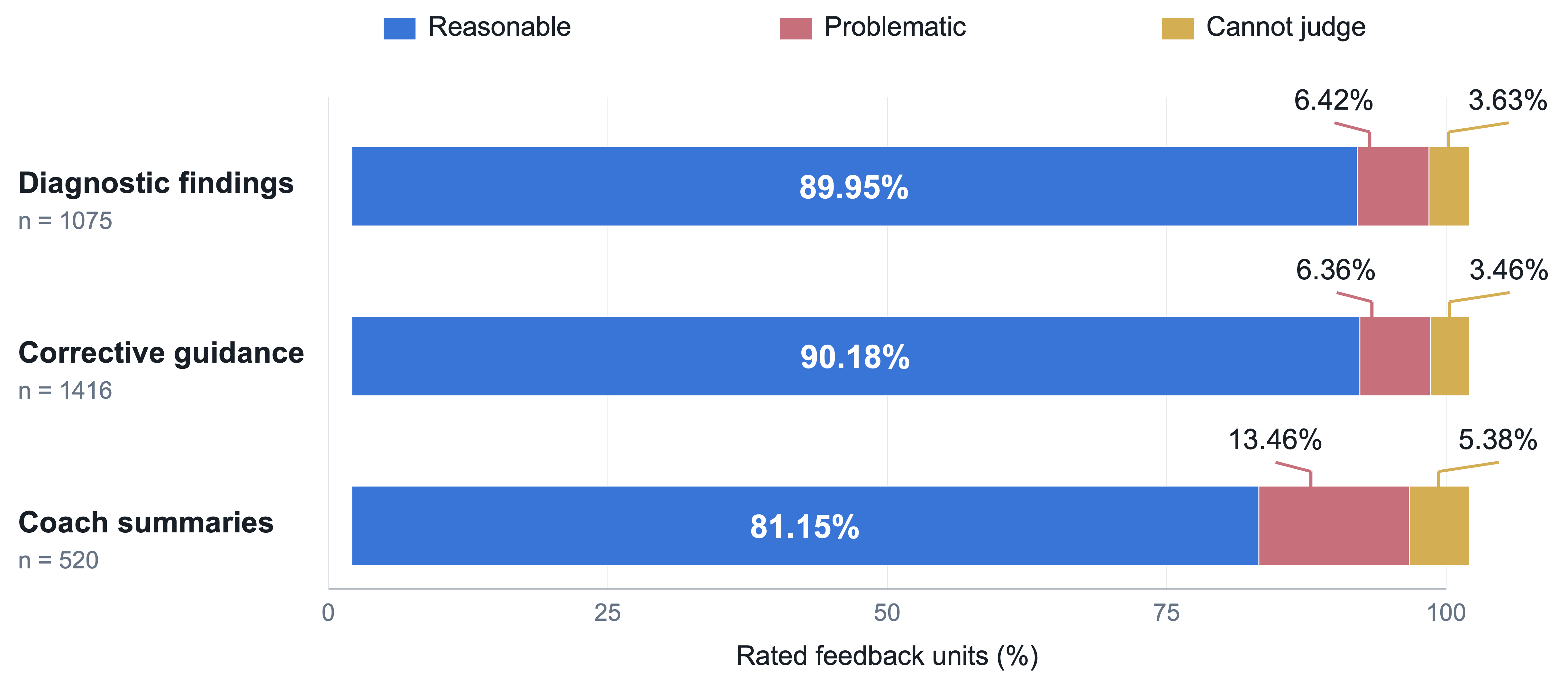}
  \caption{Human evaluation of the generated coaching feedback on 520 cases. Each bar shows the percentages of reasonable, problematic, and cannot-judge ratings, normalized over the number of assessed units $n$.
  }
  \label{fig:expert}
\end{figure}

\subsection{Main Results}

\textbf{Moment localization.}
We compare our moment localization with Uniform sampling and an AgentCoach-style locator inspired by AgentCoach~\cite{ma2026agentcoach}. Uniform samples selects assessment moments at equal time intervals within each form. AgentCoach-style locator selects the minimum or maximum of a predefined primary checkpoint. For fairness, all mothods use the same form boundaries. Both AgentCoach-style locator and Ours additionally share the same predefined static search ranges, while ours retains its geometric conditions and temporal constraints.

~\cref{tab:localization_results} compares the moment localization performance of these methods. Our method achieves an MAE of 0.343\,s, an nMAE of 2.18\%, and a MaxAE of 0.500\,s. Uniform and AgentCoach-style obtain MAEs of 1.576\,s and 1.410\,s, respectively, with maximum errors of 4.167\,s and 4.033\,s. These results demonstrates that our method obtains lowest moment localization error.

\begin{table}[t]
  \centering
  \small
  \caption{\textbf{Moment localization on seven intermediate moments from one instructor video.} The manually provided final-posture boundaries are excluded. Lower is better for all metrics.}
  \label{tab:localization_results}
  \begin{tabular}{@{}lrrr@{}}
    \toprule
    Method & MAE (s) & nMAE (\%) & MaxAE (s) \\
    \midrule
    Uniform & 1.576 & 8.50 & 4.167 \\
    AgentCoach-style & 1.410 & 7.68 & 4.033 \\
    Ours & \textbf{0.343} & \textbf{2.18} & \textbf{0.500} \\
    \bottomrule
  \end{tabular}
\end{table}

\begin{figure*}[t]
  \centering
  \includegraphics[width=1.0\linewidth]{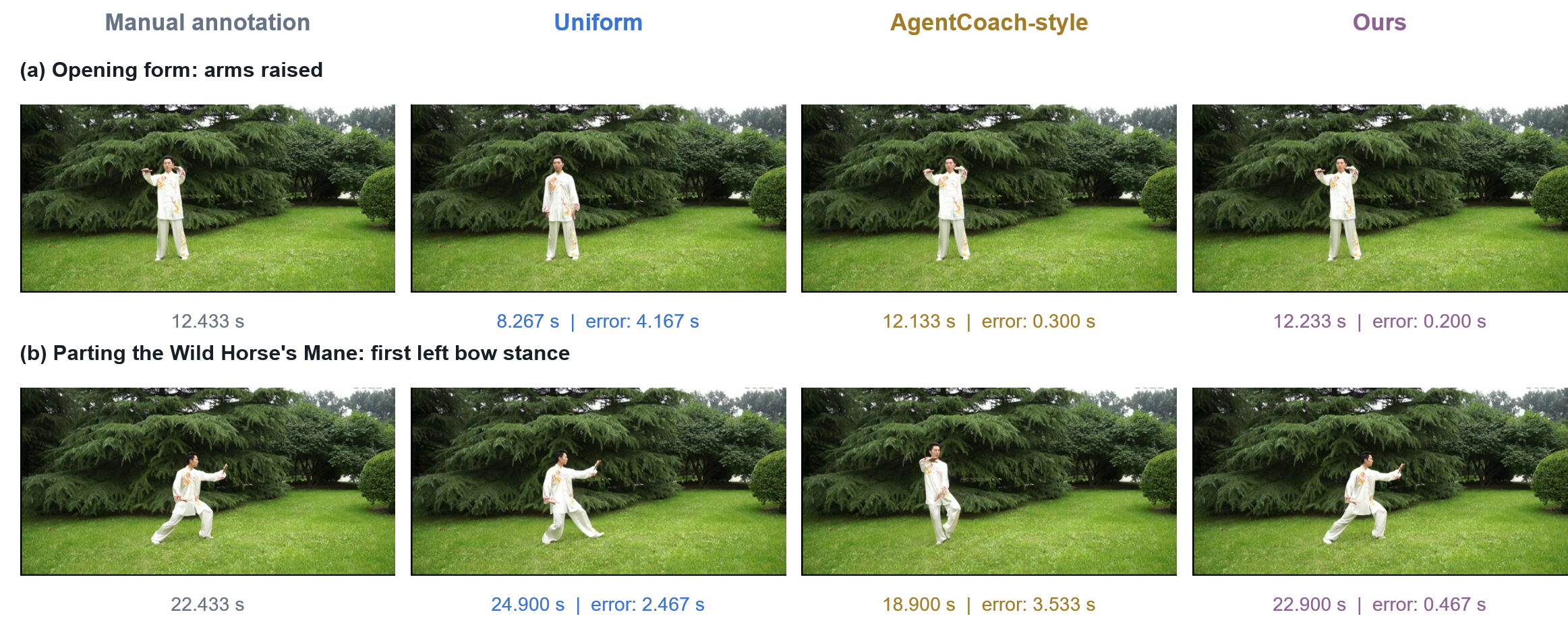}
  \caption{\textbf{Examples of moment localization results}. From left to right, the columns show manually annotated frames and those located by Uniform, AgentCoach-style, and Ours.}
  \label{fig:moment_localization}
\end{figure*}

~\cref{fig:moment_localization} illustrates representative localization results. Example (a) shows that Uniform sampling locates a moment from another action phase. In example (b), AgentCoach-style locates a moment showing ball-holding pose rather than the intended bow-stance pose, producing an error of 3.533\,s, compared with 0.467\,s for Ours. Therefore, our method achieves the best overall localization performance.

\textbf{Coaching feedback.}
We report human evaluation on 520 cases, comprising 240 final postures and 280 intermediate moments. Four volunteers with prior Tai Chi experience reviewed the generated feedback after receiving two hours of training from a Tai Chi expert. Each case was assessed by one reviewer, who could consult the technical instructions, paired instructor and practitioner keyframes, the corresponding form-level video, and the complete routine video alongside the generated feedback.

The evaluation includes 1,075 diagnostic findings, 1,416 corrective guidance sentences, and 520 coach summaries. ~\cref{fig:expert} reports the proportions of reasonable, problematic, and cannot-judge ratings. The trained reviewers rate most assessed feedback units as reasonable: 89.95\% of diagnostic findings, 90.18\% of corrective guidance sentences, and 81.15\% of coach summaries. Put it together, 88.5\% of the 3,011 annotated items were reviewed as reasonable. These results proves the effectiveness of the proposed method in generating reasonable coaching feedback.

\subsection{Ablation Studies}

\textbf{MLLM input configurations.} To investigate the contribution of each component to coaching feedback generation, we ablate the inputs to the MLLM. ~\cref{tab:feedback_settings} summarizes seven settings for ablation study, which are evaluated on 30 target moments from three practitioners, with ten moments per practitioner. Setting A uses the practitioner video only, B adds an instructor video, and C further adds technical instructions. D replaces the videos with paired instructor and practitioner keyframes while retaining the instructions. Our method, TaiChiCoach uses technical instructions and checkpoint measurements without visual input. TaiChiCoach + PKF adds the same paired keyframes used by D. Setting Rule uses the same structured input as TaiChiCoach, but generates feedback using fixed decision rules and templates instead of MLLM reasoning.

\begin{table}[t]
  \centering
  \small
  \setlength{\tabcolsep}{2pt}
  \caption{Feedback generation settings on 30 target moments. PKF denotes paired practitioner and instructor keyframes.}
  \label{tab:feedback_settings}
  \resizebox{\columnwidth}{!}{\begin{tabular}{@{}lcccccc@{}}
      \toprule
      Setting
      & \shortstack{Practitioner\\video}
      & \shortstack{Instructor\\video}
      & \shortstack{Technical\\instructions}
      & \shortstack{Paired\\keyframes}
      & \shortstack{Checkpoint\\data}
      & MLLM \\
      \midrule
      A    & $\checkmark$ & -- & -- & -- & -- & $\checkmark$ \\
      B    & $\checkmark$ & $\checkmark$ & -- & -- & -- & $\checkmark$ \\
      C    & $\checkmark$ & $\checkmark$ & $\checkmark$ & -- & -- & $\checkmark$ \\
      D    & -- & -- & $\checkmark$ & $\checkmark$ & -- & $\checkmark$ \\
      TaiChiCoach    & -- & -- & $\checkmark$ & -- & $\checkmark$ & $\checkmark$ \\
      TaiChiCoach + PKF  & -- & -- & $\checkmark$ & $\checkmark$ & $\checkmark$ & $\checkmark$ \\
      Rule & -- & -- & $\checkmark$ & -- & $\checkmark$ & -- \\
      \bottomrule
    \end{tabular}}
\end{table}

\begin{figure*}[t]
  \centering
  \includegraphics[width=\linewidth,height=0.83\textheight,keepaspectratio]{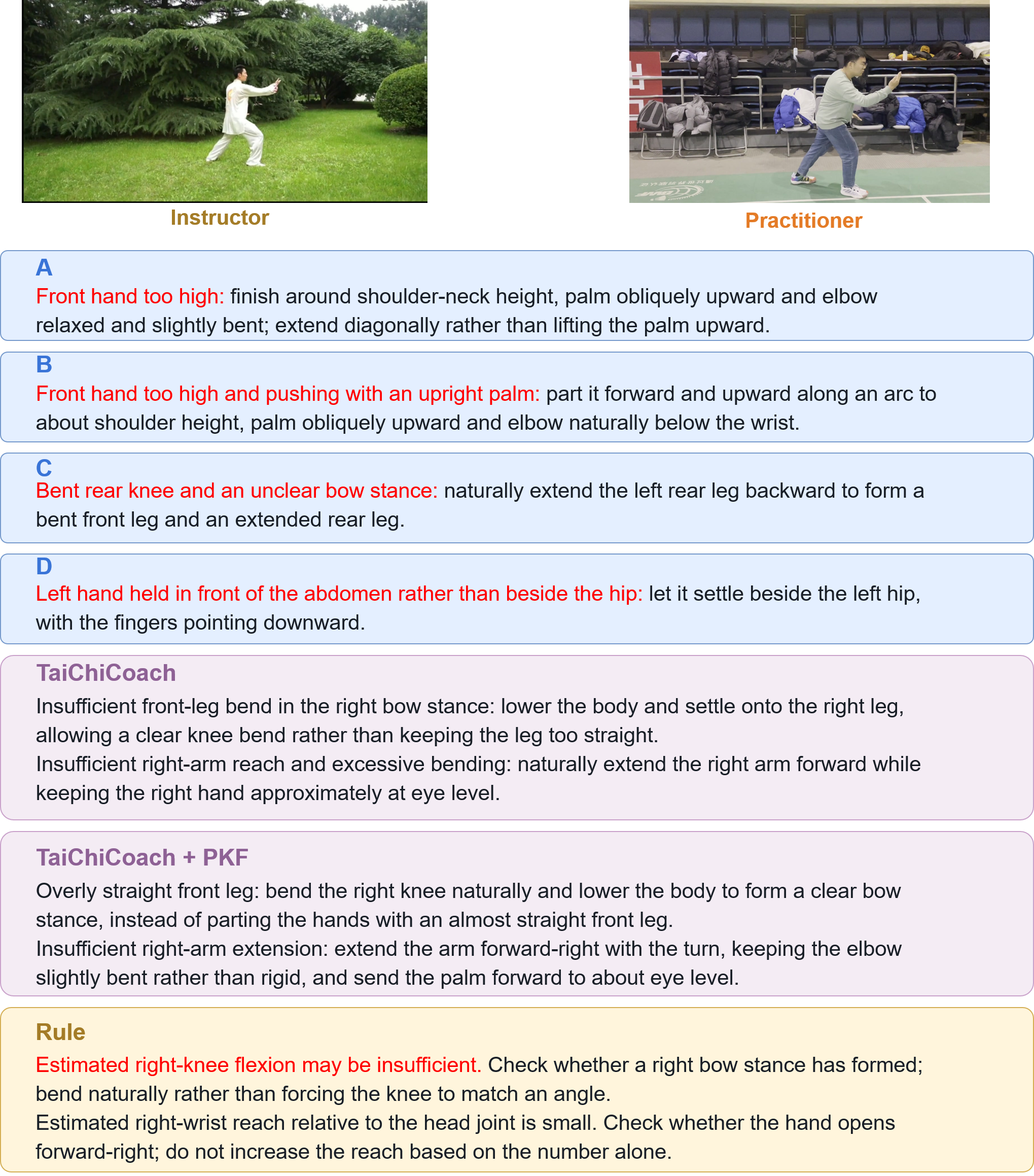}
  \caption{Coaching Feedback excerpts across seven input configurations for the same practitioner and target moment. The image pairs are shown for context and are used as model inputs only in settings D and TaiChiCoach+PKF. Inaccurate statements are highlighted in red. Box colors indicate different setting groups, not feedback correctness.
  }
  \label{fig:seven_settings}
\end{figure*}

~\cref{fig:seven_settings} presents coaching feedback excerpts for the same practitioner's second right bow-stance parting moment across all settings. Incorrect statements in the coaching feedback are highlighted in red. We can observe that all settings except TaiChiCoach and TaiChiCoach + PKF exhibit varying degrees of errors, demonstrating the effectiveness of our method.

%% file: sec/5_conclusion.tex
\section{Conclusions}
\label{sec:conclusion}

This work presents TaiChiCoach, an instruction-guided framework for Tai Chi AQA that generates coaching feedback without task-specific quality annotations and additional model training. By combining technical instructions with reconstructed 3D poses, TaiChiCoach introduces Instruction-Guided Checkpoint Design to obtain computable checkpoints from technical instructions. Then, Checkpoint-based Motion Localization identifies relevant assessment moments based on these checkpoints. Finally, Evidence-grounded Feedback Generation employs MLLM to identify execution errors and generate coaching feedback based on explicit pose comparisons between instructors and practitioners. TaiChiCoach achieves an agreement rate of 88.5\% on 240 practitioner videos, indicating the consistency between its generated feedback and human judgments.